\documentclass[10pt,twocolumn,letterpaper]{article}
\usepackage[pagenumbers]{cvpr}
\usepackage{colortbl}
\usepackage[T1]{fontenc}
\usepackage{microtype}
\usepackage{mathtools}
\usepackage{placeins}
\definecolor{ontolight}{HTML}{EFF4F7}
\newcommand{\method}{\textnormal{\textsc{Onto}}\xspace}
\newcommand{\model}{\textnormal{\textsc{Onto}}\xspace}
\newcommand{\oursrow}{\rowcolor{ontolight}}
\setlist[itemize]{leftmargin=*,topsep=2pt,itemsep=1pt,parsep=0pt}
\usepackage{needspace}
\definecolor{cvprblue}{rgb}{0.21,0.49,0.74}
\usepackage[pagebackref,breaklinks,colorlinks,allcolors=cvprblue]{hyperref}
\usepackage[capitalize]{cleveref}
\title{Being Before Seeing:\\Persistent Video Worlds on Geometric Scaffolds}
\IfFileExists{latexml.sty}{\usepackage{latexml}}{\newif\iflatexml}
\iflatexml
\usepackage{authblk}
\author[1,2]{Yi-Hua Huang}
\author[2]{Peter Hedman}
\author[2]{Tuotuo Li}
\author[1]{Ziyi Yang}
\author[2]{Jan-Michael Frahm}
\author[2]{Johannes Kopf}
\author[1]{Xiaojuan Qi}
\affil[1]{University of Hong Kong, Hong Kong}
\affil[2]{Meta}
\else
\author{
  Yi-Hua Huang\textsuperscript{1,2}\qquad Peter Hedman\textsuperscript{2}\qquad Tuotuo Li\textsuperscript{2}\qquad Ziyi Yang\textsuperscript{1}\\[2pt]
  Jan-Michael Frahm\textsuperscript{2}\qquad Johannes Kopf\textsuperscript{2}\qquad Xiaojuan Qi\textsuperscript{1}\\[5pt]
  {\normalsize \textsuperscript{1}University of Hong Kong, Hong Kong\qquad \textsuperscript{2}Meta}
}
\fi
\hypersetup{pdftitle={Being Before Seeing: Persistent Video Worlds on Geometric Scaffolds},
  pdfauthor={Yi-Hua Huang, Peter Hedman, Tuotuo Li, Ziyi Yang, Jan-Michael Frahm, Johannes Kopf, Xiaojuan Qi},
  pdfdisplaydoctitle=true}
\begin{document}
\twocolumn[{
  \renewcommand\twocolumn[1][]{##1}
  \maketitle
  \centering
  \includegraphics[width=1\textwidth]{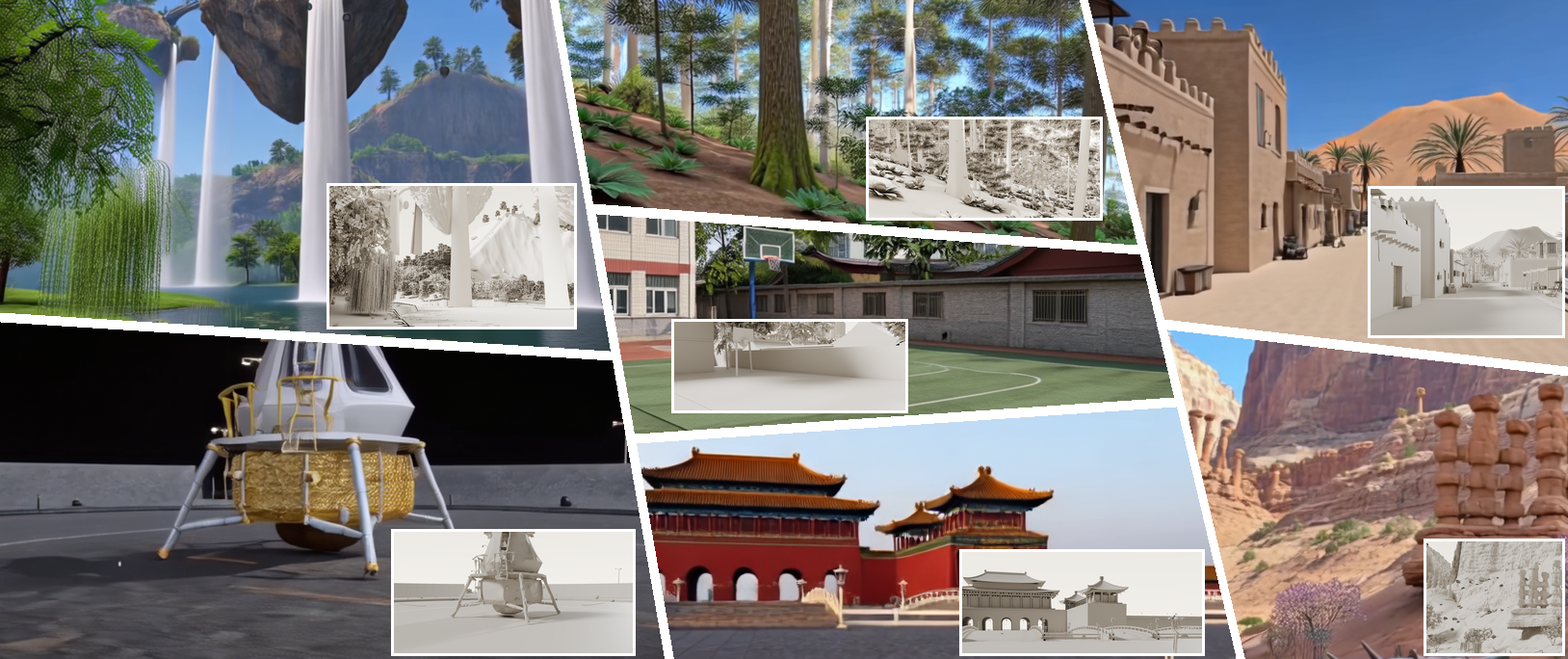}
\par\vspace{-2mm}
\captionof{figure}{\textbf{World Generated by \model.}
Our method (\method) creates a persistent 3D world and then renders views from it with spatial memory.
The 3D scaffold (insets) also serves as a proxy for editing, simulation, and interaction. To support fast, low compute construction of large 3D worlds, we introduce Scene Harness, which generates 500\,m-tile scenes with lightweight LLMs in under five minutes on average.}
\label{fig:teaser}
\vspace{3mm}
}]
\begin{abstract}
Interactive video worlds for self-driving, embodied AI, and entertainment require controllable navigation, persistent appearance, and dynamic environments that respond to actions and simulation.
Existing camera-conditioned \emph{causal, few-step} video models often drift from conditional camera trajectories, especially during turns, mislocalize memory inferred from generated frames, and render inconsistent revisits.
\method\ grounds its causal, few-step renderer in an explicit 3D scaffold established before rendering: it conditions on scaffold depth to follow camera controls, stores generated appearance in memory attached to the scene and moving objects, and retrieves this memory on revisits and during object motion.
The scaffold also provides a common interface for user actions, physics simulation, and game logic, enabling shared exploration and editing, dynamic objects with persistent appearance, programmable gameplay, and simulations of fluids, fire, and smoke.
Across our experiments, \method\ precisely tracks camera controls, renders consistent revisits, and shows little image-quality degradation, outperforming the causal few-step video world models we evaluate and baselines that place memory with the same scaffold.
The same simulated robot trajectory can be rendered under different prompts, offering a route to visual data generation for embodied AI.
Scaffolds can be authored from a single photo or text prompt via coding agents, or imported from real-world captures and game engines.
We introduce \emph{Scene Harness}, an optional outdoor authoring tool that encapsulates construction at every level behind semantic parameters set by a lightweight LLM.
It builds a 500\,m tile in under five minutes on average at low per-tile compute, spanning cities, towns, villages, and natural landscapes in ancient, modern, and futuristic settings.
\end{abstract}
\section{Introduction}
\label{sec:intro}
Interactive video world models aim to generate environments that users and agents can actively \emph{roam}: the camera can turn, travel, and later return to the same place while the world remains the same. This capability is central to simulation for autonomous driving~\cite{gaia1,gaia2}, embodied policy evaluation and training~\cite{worldeval,ctrlworld,cosmos,dreamerv3}, and interactive entertainment~\cite{gamengen}. In practice, however, many systems are built on autoregressive video models conditioned on camera controls, where the only state is the previously generated pixels. This makes long-horizon 3D persistence fragile: the model can only attend to a finite KV-cache sliding window of recent history, effectively forgetting anything earlier, so revisiting a place comes with no guarantee of consistency.

A common strategy is to \emph{patch in} explicit structure after the fact: estimate 3D (e.g., depth and pose) from generated frames and store a 3D memory that conditions future generation~\cite{spmem,memoryforcing,lsmworld,lyra2,mosaicmem}. While promising, this creates a tight feedback loop: generation quality limits 3D estimation; estimation error corrupts memory placement; corrupted memory then conditions the next generation step. Over long trajectories, this coupling can lead to error accumulation and eventual breakdown of both appearance and geometry.

\begin{figure}[t]
\centering
\setlength{\unitlength}{\linewidth}%
\begin{picture}(1,0.4034)
\put(0,0){\includegraphics[width=\linewidth]{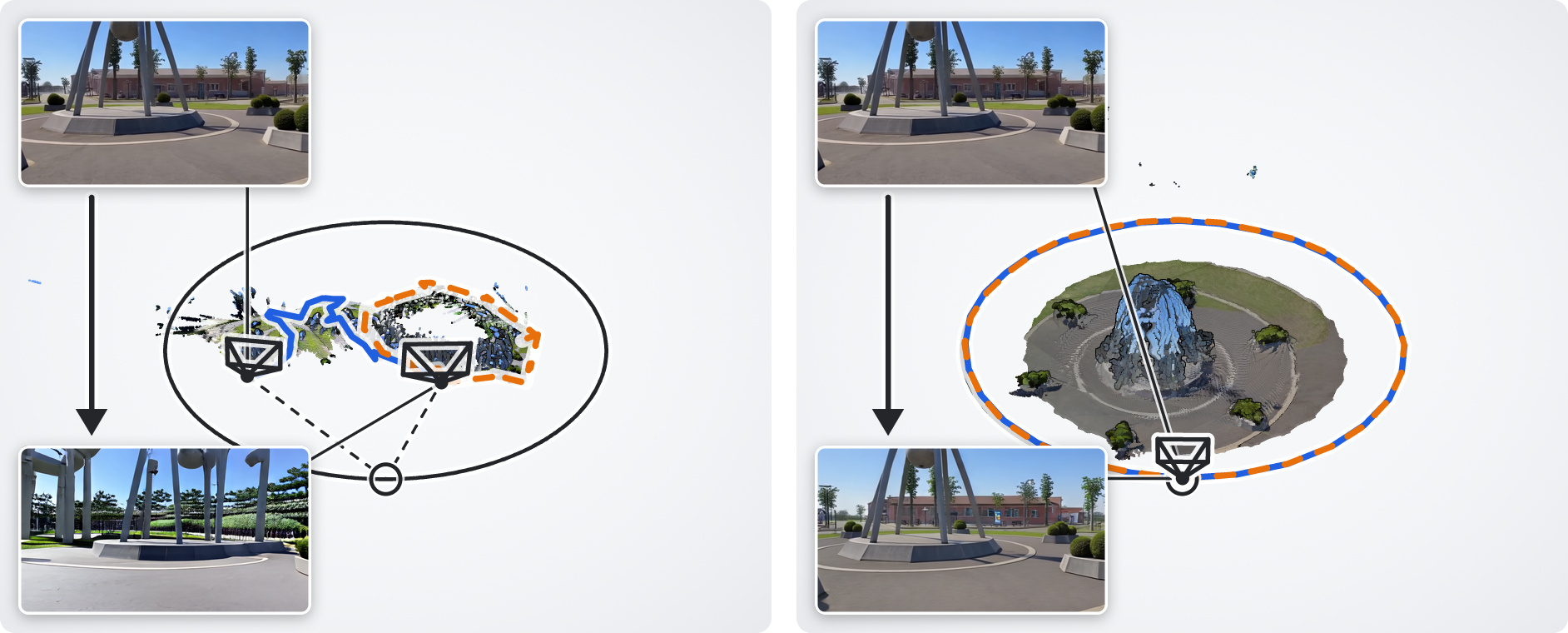}}
\put(0.3328,0.24416){\includegraphics[width=0.14756\linewidth]{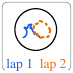}}
\put(0.84076,0.24416){\includegraphics[width=0.14756\linewidth]{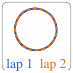}}
\end{picture}\\[1pt]
\makebox[0.49204\linewidth][c]{\small MosaicMem$^\S$}\hspace{0.01592\linewidth}%
\makebox[0.49204\linewidth][c]{\small \model{} (ours)}
\par\vspace{-3pt}
\caption{\textbf{\model\ follows the orbit trajectory; MosaicMem$^\S$ + VGGT-$\Omega$ drifts.} When generated views are inconsistent in 3D, camera poses and point clouds are reconstructed inaccurately. These errors misplace spatial memory, which conditions subsequent generation and amplifies the visual inconsistency. }
\label{fig:camera_paths}
\vspace{-6mm}
\end{figure}

We make this dilemma concrete with a case study (Fig.~\ref{fig:camera_paths}). VGGT-$\Omega$~\cite{vggtomega} recovers camera trajectories with little error from clean real-captured videos, but estimates substantial trajectory drift in pure-video outputs. In MosaicMem$^\S$ ($^\S$: our reproduction), depth estimated from generated frames drifts over repeated laps, and using this drifting depth to place and retrieve memory further degrades revisits, which is an instance of compounding error between 3D estimation and 3D-memory conditioning.

\begin{figure*}[!t]
\centering
\includegraphics[width=1\textwidth]{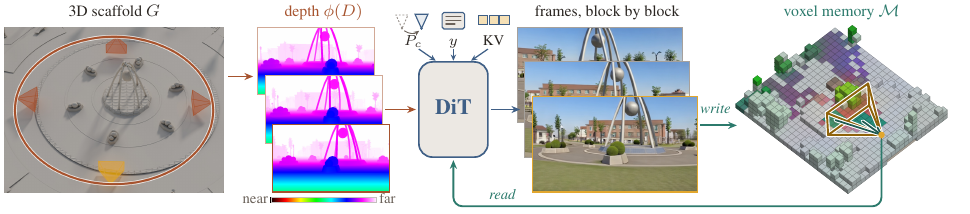}
\par\vspace{-3mm}%
\caption{\textbf{Overview.} The scaffold $G$ fixes the world before video generation. Its depth $\phi(D)$ guides the DiT, and its camera rays address persistent voxel memory $\mathcal M$ (shown by the PCA of its features). Frames, generated causally in two denoising steps, write features to $\mathcal M$; every four blocks, $\mathcal M$ is also rendered into upcoming views. $P_c$: relative Pl\"ucker rays; $y$: text prompt; KV: at most three earlier blocks.}
\label{fig:method}
\vspace{-4mm}%
\end{figure*}

Our core insight is to \emph{commit to existence before appearance}: \emph{being before seeing}. \method\ fixes an explicit 3D proxy, a persistent scaffold, before any frame is generated and gives it two roles (Fig.~\ref{fig:method}): its depth controls each new view, and its voxels hold the features the renderer generates, addressed by geometry rather than by generated pixels. The renderer is trained to read back the features visible from the current camera, and because the scaffold and its memory hold the world state, this causal few-step renderer streams with a short context. This lets \method\ track camera controls and keep revisited places consistent (Sec.~\ref{sec:exp_camera}). Depth serves as a shared geometric interface between real videos and constructed worlds, enabling training on real videos.

The depth interface also makes scaffold acquisition flexible (Sec.~\ref{sec:exp_revisit}): a 3D source need only support depth rendering, without requiring a complete, smooth mesh. Existing scans, game environments, asset libraries, and 3D datasets provide abundant reusable geometry, while methods such as 3DGS~\cite{kerbl3dgs} can reconstruct real scenes from captured images and render expected termination depths. Modern coding agents further enable detailed, customized scaffolds from text descriptions or image references, with fine-grained control over scene content and spatial layout. To make large scenes practical under limited time and token budgets, we introduce \emph{Scene Harness}: a \emph{scene language} of compositional functions spanning multiple levels of abstraction. Each function encapsulates low-level construction logic and exposes only high-level semantic controls, letting a lightweight LLM (e.g., Haiku or Luna) assemble a 500\,m tile (\(<5\) minutes on average) within a constrained, ``safe'' action space. A boundary protocol supports stitching tiles into larger scenes.

The explicit 3D world state further supports editing, physical simulation, games, multiplayer shared exploration, and dynamics (Sec.~\ref{sec:exp_apps}). Multiple players can share the world and its spatial memory without the cross-player attention used in Solaris~\cite{solaris}. Geometric scaffold determine how the world evolves. This allows simulation environments to be rendered with varied visual styles, and game mechanics to be experienced through immersive generated views. Skeletal animation and particle simulation further enable non-rigid motion and dynamic effects such as fluids and smoke.

\noindent Our contributions are:
\begin{itemize}
\item \emph{Geometry before appearance.} A world model that creates a persistent 3D world before video generation and uses it both to control new views and to address memory.
\item \emph{Scaffold-addressed feature memory.} A causal few-step renderer writes its generated features onto the scaffold and learns to read them back, making revisiting consistent.
\item \emph{Applications enabled by explicit 3D world.} An explicit 3D world unlocks interactive editing, simulation, gaming, multiplayer experiences, and dynamics.
\end{itemize}
\section{Related Work}
\label{sec:related-work}

\noindent\textbf{Geometry-first video generation.}
Neural rendering has long turned proxies such as semantic maps, game G-buffers, imperfect meshes, and voxel worlds into photorealistic images~\cite{wang2018vid2vid,richter2021epe,thies2019deferred,hao2021gancraft}, frame by frame or with per-scene optimized appearance, without generator-written memory or camera-conditioned streaming. World-consistent vid2vid~\cite{mallya2020worldconsistent} projects earlier outputs through estimated 3D structure into guidance images for later frames, and explicit geometry now guides many video generators~\cite{gta,dai2025fantasyworld,wonderjourney,hunyuanworld,hyworld2,marble}.
Recent work renders coarse meshes, G-buffers, map layouts, or simulated scenes with video priors~\cite{cai2024generativerendering,liang2025diffusionrenderer,nvidia2025cosmostransfer1,deng2024streetscapes,kim2025videofrom3d,chen2026dar,huang2026generativeworldrenderer,zeng2026rgbxnext,vuong2026fixanything,gu2026gorenderer,liu2026realwonder,cai2026liver,chen2026worldnarrative,c2r}, keeps game or program state in an engine while a generator supplies appearance~\cite{meng2026marionette,cwm,pwm,zhan2026magpie,codevideomodel}, or first generates and caches a 3D proxy~\cite{fridman2023scenescape,hollein2023text2room,fang2026spatialcrafter,zheng2026versecrafter,chen2026pantheon360,sun2026abot3dworld,kong2025worldwarp,wang2025evoworld}.
Procedural construction, scene agents, and program tools~\cite{infinigen,sun2023threedgpt,zhang2024cityx,worldlabs3dascode,scenex,scene_language,scenecraft_agent,holodeck,worldclaw,ellis2021dreamcoder,cai2023latm,yuan2024craft} can supply scaffolds.
AlayaRenderer-Flash~\cite{lin2026speedofplay} and Magpie~\cite{zhan2026magpie} stream video from engine G-buffers or white-box frames with temporal or frustum-retrieved history, Closing the Loop~\cite{ma2026closing} reinserts pose-matched latent chunks into the KV cache without training, GEN3C~\cite{gen3c} renders a point-cloud cache from estimated depth, MoVerse~\cite{zhou2026moverse} renders a Gaussian scaffold lifted from a generated panorama, and PERSIST~\cite{garcin2026persist} evolves a latent 3D state.
\method\ instead writes generated features onto a scaffold with a causal few-step renderer reading them back.

\noindent\textbf{Memory representations.}
VMem~\cite{vmem} associates stored views with the surfels they observe; SPMem~\cite{spmem} organizes past observations in a reconstructed 3D spatial map; Memory Forcing~\cite{memoryforcing} retrieves historical frames using estimated 3D locations in Minecraft; keyframe memories retrieve earlier observations~\cite{worldmem,contextasmemory}.
Caches of point clouds and posed depth provide reprojected view conditioning~\cite{gen3c,spatia,persistentwm,voyager,lyra2,wang2026anchorweave,zhao2026geostream}.
Latent memories attach features to estimated structure: latent tokens~\cite{lsmworld}, video-VAE descriptors on a point cloud from context frames~\cite{gu2026e3c}, diffusion latents on 3D Gaussians~\cite{chen2026robustdreamer}, and retrieved spatial patches~\cite{mosaicmem,qian2026matrixgame35}; WorldCrafter~\cite{worldcrafter} uses implicit memory.
Geometry estimated from generated frames~\cite{cut3r,vggt,da3} inherits their inconsistencies; like MegaSaM~\cite{megasam}, VGGT-$\Omega$~\cite{vggtomega} estimates cameras and depth from real video.
\method's memory addresses come from the supplied scaffold instead.

\noindent\textbf{Training for causal video generation.}
Self Forcing~\cite{self_forcing} and subsequent forcing variants, including Causal, Memory, Resampling, and Rolling Forcing~\cite{causal_forcing,memoryforcing,resampling_forcing,rollingforcing}, address autoregressive training and memory use. LongLive~\cite{longlive,longlive2} and distribution-matching distillation~\cite{dmd,dmd2,yin2025causvid} enable fast generation; longer rollouts, error recycling, and on-policy self-distillation improve stability~\cite{cui2025selfforcingminutescalehighqualityvideo,li2025stable,liu2026opsdv}.

\noindent\textbf{Concurrent work.}
Several recent efforts focus on rendering persistent, proxy, or agent-built geometric worlds~\cite{huang2026worldweave,xu2026proxy2world,fang2026coder,wu2026boxworld,liu2026anygamerenderer,cao2026fourdirector} or address visual memories with 3D geometry~\cite{yang2026gear,choi2026l3gworld,he2026ppmem,yu2026gsexplorer,zhu2026demiurge}.
LSM\cite{lsmworld} estimates point clouds using DAv3~\cite{da3} from the generated frames to construct spatial memory, limited to short and simple trajectories.
WorldWeave~\cite{huang2026worldweave} queries a growing geometric world through a read-only interface without writing generated results back, and GEAR~\cite{yang2026gear} attends to stored frame latents through depth estimated from the generated frames. \method\ writes generated features onto a scaffold committed before generation and reads them back during causal few-step streaming.
\section{Method}
\label{sec:method}
\noindent\textbf{Overview.}
\method\ makes world state explicit in two complementary parts: a metric scaffold $G$ controls each view through its depth, and a persistent appearance memory $\mathcal M$, addressed by $G$ and read by a learned renderer, records what has been generated (Fig.~\ref{fig:method}).
Together they let the renderer follow camera controls and return to visited places with consistent appearance.
This is \emph{being before seeing}: the scaffold, committed before rendering, establishes what exists, while the video model determines how it looks.

\subsection{Being}
\label{sec:world-program}

\noindent\textbf{Diverse and scalable geometry sources.}
We use depth maps as the geometric control interface, rather than the clay (``white-model'') renderings~\cite{xu2026proxy2world,c2r} or purpose-built proxy representations~\cite{cwm,pwm} used in prior work. This choice broadens the range of compatible 3D sources: a representation need only support depth rendering, without requiring a complete, smooth mesh (Fig.~\ref{fig:sources}).
The scaffold $G$ can therefore be obtained from reconstruction pipelines, existing 3D content, or automated scene construction tools. Real-world scenes can be captured through scanning or reconstructed using methods such as NeRF~\cite{mildenhall2021nerf} and 3DGS~\cite{kerbl3dgs}, with depth derived directly from the representations. Game-engine environments, asset libraries, and 3D datasets provide a rich supply of existing scenes and objects. Modern coding agents, such as Claude Code and Codex, further enable the construction of detailed scenes from text descriptions or image references, translating prompts into spatial layouts and geometry (Fig.~\ref{fig:img2world}). Together, these sources support flexible scaffold acquisition and construction, with continued advances in LLMs and coding agents offering potential gains in scene complexity and fidelity to the input prompts.

\begin{figure}[!t]
\centering
\includegraphics[width=\columnwidth]{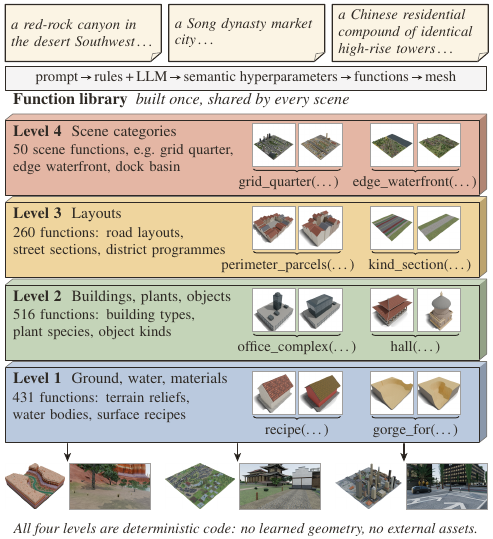}
\par\vspace{-3mm}%
\caption{\textbf{Multilevel functions for fast, low compute scene \mbox{construction.}} Each level encapsulates construction behind semantic hyperparameters, which rules and a lightweight LLM set; every build is audited and repaired, and a quality gate checks the result.}
\label{fig:3d_stack}
\vspace{-4mm}%
\end{figure}

\noindent\textbf{Scene Harness.}
\label{sec:scene-language}
Direct scene construction with flagship LLM-based coding agents can incur substantial compute and long generation times, particularly for large scenes. To reduce this overhead, we provide an optional scene harness that encapsulates low-level construction at each level of the hierarchy in reusable functions exposing only semantic parameters. A lightweight LLM resolves the remaining semantic choices and sets these parameters, while the functions carry out the detailed construction. The hierarchy ranges from 50 scene functions through 260 layout functions and 516 building, plant, and object functions to 431 ground, water, and material functions (Fig.~\ref{fig:3d_stack}). A boundary protocol, supporting incremental expansion, stitches 500\,m scene tiles into larger worlds.

\subsection{Seeing}
\label{sec:depth-interface}
We build the video renderer on Wan2.2-TI2V-5B~\cite{wan}.
Scaffold depth $D$ constrains scene layout and camera-induced motion, while visible memory features provide appearance information retrieved from previously generated views.
We map $D$ to a three-channel image $\phi(D)$ and encode it with the VAE, and use Pl\"ucker ray maps~\cite{cameractrl} to represent relative camera motion across frames.
A conditioning branch jointly injects depth latents, camera rays, and visible memory features into multiple layers of the DiT backbone through residual connections.
These signals guide generation with explicit geometry, camera motion, and persistent memory, while the learned video prior generates realistic appearance.

\subsection{Remembering}
\label{sec:spatial-memory}
Our spatial memory $\mathcal M$ stores VAE features on voxel faces for retrieval when a location is revisited. Our custom CUDA voxel-splatting library uses scaffold depth and camera parameters to associate pixels with voxel faces and renders all memory maps at image resolution. The voxel width is 0.2\,m at inference and 0.1--0.5\,m during training.
We render a voxel-face ID map and a replacement mask, then write or update each selected face with the VAE feature. For view distance $z$ and incidence angle $\vartheta$, replacement uses the score
\begin{equation}
s=\min\!\big(z/d^\ast,\,d^\ast/z\big)\,\max(\cos\vartheta,0),
\label{eq:main-write}
\end{equation}
where $d^\ast$ is the reference distance at which a $32\times32$-pixel latent token approximately spans one face, capped at 8\,m. Scores are quantized into three tiers: each face retains the highest tier observed.
After each block, each selected face takes its feature from the generated cell covering most of it, if their scaffold depths agree.
For the current view, we render a stored feature map and an occupancy mask. A learned $16\times16$, stride-16 convolution maps them to VAE feature resolution; the resulting features are patchified and added residually to the backbone.
Reads take the frontmost stored face within one voxel width of the scaffold depth, and empty cells read zero, leaving first appearances to the depth-conditioned prior; every four blocks, the memory's surface features are also rendered into the views of the next four blocks and encoded into a reference latent for residual adapters and the output head.

\begin{figure*}[t]
\centering
\includegraphics[width=1\textwidth]{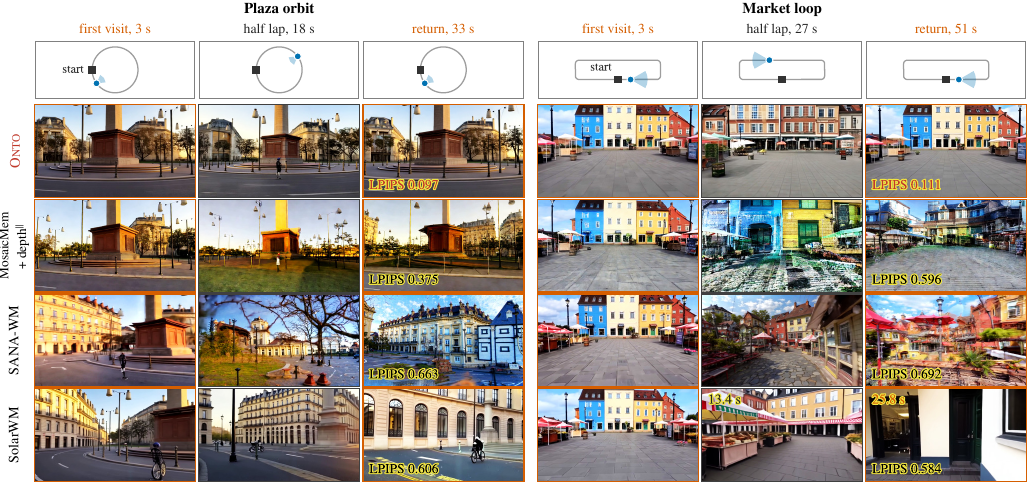}
\par\vspace{-3mm}
\caption{\textbf{\model\ keeps places consistent on exact returns.} A plaza orbit and market loop, with all models starting from the same frame~0. Columns show the first visit, half a lap later, and the exact return; labels give mean return LPIPS, lowest for \model. SolarWM uses a 0.25 camera-translation scale; its last two market tiles (13.4, 25.8\,s) precede its collapse at 26.8\,s.}
\label{fig:gl_compare}
\vspace{-4mm}%
\end{figure*}

\subsection{Streaming}
\label{sec:training}
Exploration and interaction require generation to proceed as user actions arrive, with future inputs still unknown.
We target \emph{causal, few-step} rendering: causal generation supports incremental continuation from current inputs and past context, while few-step denoising reduces the computation required to produce each new block.
Since the scaffold and its memory hold the world state, the renderer streams with a short causal context: it generates video in blocks of eight latents frames, each attending to at most three earlier blocks. \method\ uses two function evaluations (NFE) per block.

\noindent\textbf{Three-stage training.}
A bidirectional teacher first learns depth conditioning and memory reading in flow matching.
Teacher forcing then trains a block-causal copy to continue ground-truth earlier blocks, clean or perturbed by replayed errors~\cite{li2025stable}.
The student is initialized by this causal model with an added-on finetuned few-step LoRA~\cite{lora} adapter~\cite{longliveplug}.
It learns on its own rollouts through Self Forcing~\cite{self_forcing,cui2025selfforcingminutescalehighqualityvideo} and distribution matching~\cite{dmd,dmd2}, with the guided teacher and a learned critic as the real and fake scores.

\section{Experiments}
\label{sec:experiments}

\subsection{Experimental Setup}
\label{sec:exp_protocol}
\noindent\textbf{Data.}
We train predominantly on real videos with estimated metric depth, including SpatialVID~\cite{wang2025spatialvid} and DL3DV~\cite{dl3dv}, excluding held-out evaluation clips; student training mixes both datasets without per-dataset weights, each clip equally likely to be drawn.
VGGT-$\Omega$~\cite{vggtomega} provides camera, depth, and confidence annotations; DA3 metric-depth estimates~\cite{da3} recalibrate depth and camera translations in metres.
The benchmark has 125 routes through 32 various 3D scenes generated by Scene Harness for contemporary cities and historic towns, including European and Asian ones, on grid and radial-ring street networks, with metric scaffold depth and cameras; no training clip comes from these scenes.
Each 961-frame route is an orbit, spin, loop, or shuttle with \emph{exact returns}: identical camera poses at least 128 frames apart, beyond the recent-frame context (Fig.~\ref{fig:gl_compare}). We also evaluate on eight more scenes, 28 real captures and 32 real videos.

\begin{table*}[!t]
\centering

\caption{\textbf{Video benchmark on 3D scenes, grouped by inputs.} \model leads in camera accuracy, return consistency, and loop closure. Results are averaged over 32 scenes;
Inputs: I, start image; C, cameras; D, scaffold depth; all methods receive text prompts.
}
\label{tab:main_comparison}
\vspace{-3mm}%
\scriptsize
\setlength{\tabcolsep}{2.0pt}%
\begin{tabular}{l c c c c ccc cc ccccccc c}
\toprule
& & & & & \multicolumn{2}{c}{Camera} & Return & \multicolumn{2}{c}{Closure} & \multicolumn{7}{c}{VBench} & Long \\
\cmidrule(lr){6-7}\cmidrule(lr){8-8}\cmidrule(lr){9-10}\cmidrule(lr){11-17}\cmidrule(lr){18-18}
Method & Inputs & NFE & fps$\uparrow$ & VRAM$\downarrow$ & RotErr$\downarrow$ & TransErr$\downarrow$ & RetDrift$\downarrow$ & PSNR$\uparrow$ & LPIPS$\downarrow$ & SC$\uparrow$ & BC$\uparrow$ & MS$\uparrow$ & DD & AQ$\uparrow$ & IQ$\uparrow$ & Q$\uparrow$ & $\Delta$IQ$\downarrow$ \\
\midrule
MosaicMem$^\S$~\cite{mosaicmem} & I, C & 4 & 4.4 & 56 & 17.80{\tiny$\pm$2.23} & 5.32{\tiny$\pm$0.27} & 12.81{\tiny$\pm$2.70} & 11.66{\tiny$\pm$0.30} & 0.476{\tiny$\pm$0.011} & 90.77 & 93.15 & 95.89 & 95.69 & \underline{51.8} & 74.9 & 79.96 & 3.93 \\
SANA-WM~\cite{sanawm} & I, C & 4+3 & \underline{5.3} & 52 & 34.31{\tiny$\pm$2.91} & 7.63{\tiny$\pm$0.18} & 63.23{\tiny$\pm$5.58} & 12.68{\tiny$\pm$0.25} & 0.623{\tiny$\pm$0.005} & 90.66 & \underline{94.18} & \underline{98.69} & 98.01 & 48.0 & 62.9 & 80.73 & 3.96 \\
SolarWM~\cite{solarwm} & I, C & 4 & 5.2 & 54 & 42.86{\tiny$\pm$3.63} & 7.91{\tiny$\pm$0.13} & 74.12{\tiny$\pm$6.13} & 9.11{\tiny$\pm$0.36} & 0.741{\tiny$\pm$0.016} & 88.24 & 93.25 & 96.74 & 98.70 & 48.0 & 56.9 & 77.95 & 19.41 \\
\midrule
MosaicMem + depth$^{\|}$ & I, C, D & 4 & 3.4 & \underline{34} & \underline{14.29}{\tiny$\pm$1.60} & \underline{5.20}{\tiny$\pm$0.38} & \underline{10.90}{\tiny$\pm$3.11} & \underline{13.96}{\tiny$\pm$0.19} & \underline{0.415}{\tiny$\pm$0.009} & \underline{92.09} & 92.00 & 97.44 & 98.93 & 51.7 & \underline{77.3} & \underline{81.80} & \underline{1.12} \\
\oursrow \model & I, C, D & 2 & \textbf{6.0} & \textbf{31} & \textbf{0.44}{\tiny$\pm$0.04} & \textbf{0.31}{\tiny$\pm$0.04} & \textbf{0.14}{\tiny$\pm$0.01} & \textbf{24.60}{\tiny$\pm$0.19} & \textbf{0.099}{\tiny$\pm$0.003} & \textbf{92.80} & \textbf{94.82} & \textbf{99.17} & 97.99 & \textbf{60.0} & \textbf{77.6} & \textbf{85.93} & \textbf{0.01} \\
\bottomrule
\end{tabular}
\vspace{-6pt}%
\end{table*}
\noindent\textbf{Baselines and metrics.}
We compare the world models MosaicMem$^\S$~\cite{mosaicmem}, SANA-WM~\cite{sanawm}, SolarWM~\cite{solarwm}
, which receive the same start image, cameras, and prompt; \model\ additionally receives per-frame scaffold depth, since committing geometry first is our approach.
$^\S$ marks our paper-based reproduction, as MosaicMem's code and weights were unavailable; MosaicMem + depth$^{\|}$ is a depth-controlled MosaicMem variant we trained on the same backbone as \model\ and with the same depth encoding and inputs.
Cameras that VGGT-$\Omega$ estimates from the generated frames give rotation and translation errors (RotErr, TransErr) and exact-return rotation drift (RetDrift).
Closure PSNR and LPIPS~\cite{lpips} compare exact-return frames without warping.
VBench~\cite{vbench} scores subject and background consistency (SC, BC), motion smoothness (MS), aesthetics (AQ), imaging quality (IQ, via MUSIQ~\cite{musiq}), the VBench quality score (Q), and dynamic degree (DD).

\subsection{World Persistence}

\noindent\textbf{Camera Control and Geometry.}
\label{sec:exp_camera}
\model\ has the lowest camera errors and return drift in Table~\ref{tab:main_comparison}, improving on each image-and-camera model in all 32 scenes.
Its trajectory follows the orbit trajecotry over repeated laps (Fig.~\ref{fig:camera_paths}).

\noindent\textbf{Breaking geometric feedback.}
Memory reconstructed from generated video inherits its camera and depth drift: placing MosaicMem$^\S$'s memory with geometry from the scaffold instead raises its closure PSNR by 0.86--1.27\,dB on the 32 test loops.
On simple revisits, where all models start from the same frame~0 and receive the same cameras, the six memory baselines in Table~\ref{tab:ablation} remain below \model\ in closure PSNR on every route; Fun-Control~\cite{wan_fun} and C2R~\cite{c2r}, chunk-bidirectional models with scaffold control but no long-term memory, also fall behind on the benchmark, at 14.13 and 12.03\,dB closure PSNR against 24.60 and 24.76\,dB for \model\ (C2R on a 32-route subset).

\noindent\textbf{Revisits.}
\model\ has better closure PSNR and LPIPS than each image-and-camera baseline on all 32 scenes (Table~\ref{tab:main_comparison}); its closure PSNR exceeds the best of them, SANA-WM, by 11.9\,dB.
On 28 real DL3DV captures, memory raises warped revisit PSNR from 16.37 to 18.34\,dB (no baseline exceeds 13.59\,dB on the same pairs) and out-and-back closure PSNR from 19.10 to 22.98\,dB (higher on all).
On 32 real videos not used in training (16 DL3DV, 16 SpatialVID), each driven forward and back so that returns come 168--384 frames later, memory raises closure PSNR from 19.02 to 22.48\,dB.

\begin{figure}[t]
\centering
\includegraphics[width=\columnwidth]{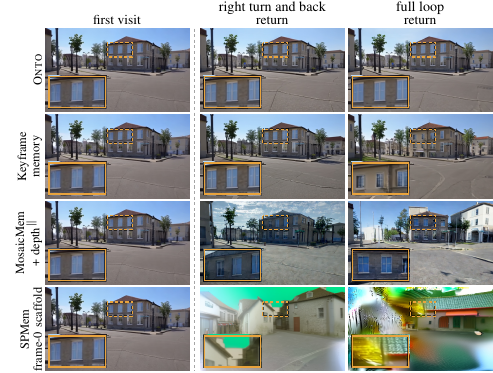}
\par\vspace{-3mm}%
\caption{\textbf{\model\ best restores the first visit on exact returns.} A turn-and-back and a loop. First column: shared first visit.}
\label{fig:tab3_returns}
\vspace{-4mm}%
\end{figure}

\noindent\textbf{Memory design.}\label{sec:exp_memory}\label{sec:exp_ablation}
In Table~\ref{tab:ablation}, closure PSNR falls from 24.60 to 17.85\,dB with memory off and to 18.46\,dB with keyframe memory (Fig.~\ref{fig:tab3_returns}). Without the rendered reference or the learned read, closure PSNR drops on every test loop, by 2.33 or 3.29\,dB respectively.
Given the same inputs and backbone, MosaicMem + depth trails \model\ on closure, camera stability, and overall VBench quality (Table~\ref{tab:main_comparison}).
\begin{table}[t]
\centering
\caption{\textbf{Spatial memory improves revisit consistency.} Top: ablations over 125 routes with matched final-stage training. Bottom: simple revisits over 32 scenes with identical starting images and cameras. $^\dagger$Scaffold depth on frame~0 only; $^{\|}$our MosaicMem variant with per-frame depth control; $^\S$our reproduction.}
\label{tab:ablation}
\vspace{-3pt}%
\scriptsize
\setlength{\tabcolsep}{2.8pt}
\begin{tabular}{l c cc cc}
\toprule
& & \multicolumn{2}{c}{Closure} & & \\
\cmidrule(lr){3-4}
Variant & RetDrift$\downarrow$ & PSNR$\uparrow$ & LPIPS$\downarrow$ & IQ$\uparrow$ & $\Delta$IQ$\downarrow$ \\
\midrule
\oursrow \model\ & \textbf{0.14} & \textbf{24.60} & \textbf{0.099} & 77.6 & 0.01 \\
Memory off                      & 13.56 & 17.85 & 0.289 & \textbf{78.3} & \textbf{$-$0.20} \\
Keyframe memory                 & \underline{12.92} & \underline{18.46} & \underline{0.265} & \underline{78.2} & \underline{$-$0.19} \\
\midrule
\multicolumn{2}{l}{\emph{Simple revisits}} & \multicolumn{2}{c}{Turn $90^\circ$ away and back} & \multicolumn{2}{c}{Near-start return} \\
\cmidrule(lr){3-4}\cmidrule(lr){5-6}
\multicolumn{2}{l}{} & PSNR$\uparrow$ & LPIPS$\downarrow$ & PSNR$\uparrow$ & LPIPS$\downarrow$ \\
\midrule
\oursrow \multicolumn{2}{l}{\model} & \textbf{26.26} & \textbf{0.066} & \textbf{26.08} & \textbf{0.061} \\
\multicolumn{2}{l}{MosaicMem + depth$^{\|}$} & 14.32 & 0.356 & 15.01 & 0.343 \\
\multicolumn{2}{l}{GEN3C~\cite{gen3c}$^\dagger$} & \underline{17.52} & 0.278 & \underline{22.69} & 0.104 \\
\multicolumn{2}{l}{Spatia~\cite{spatia}$^\dagger$} & 17.33 & 0.274 & 20.84 & \underline{0.091} \\
\multicolumn{2}{l}{Lyra~2.0 (4-step)~\cite{lyra2}$^\dagger$} & 16.86 & \underline{0.242} & 17.53 & 0.182 \\
\multicolumn{2}{l}{SPMem$^\dagger$} & 13.75 & 0.624 & 14.46 & 0.584 \\
\multicolumn{2}{l}{MosaicMem$^{\S,\dagger}$} & 13.78 & 0.374 & 13.24 & 0.358 \\
\bottomrule
\end{tabular}
\vspace{-6pt}%
\end{table}

\noindent\textbf{Quality and runtime.}\label{sec:exp_quality}
\model\ achieves the highest overall VBench quality among the evaluated methods (Table~\ref{tab:main_comparison}).
With two denoising steps per 32-frame block, the interactive player streams 5.7 frames per second in steady state on one A100-80GB GPU, including memory writes, without stalls after initial buffers of 0.74\,s.
With key/value reuse, the evaluated configuration achieves 6.0 frames per second on a single A100, including decoding, and has the lowest peak GPU memory usage in Table~\ref{tab:main_comparison}.
Together, these results demonstrate practical advantages in visual quality, streaming throughput, and GPU memory usage.

\noindent\textbf{Long horizons.}\label{sec:exp_long}
Imaging quality barely changes over the one-minute routes ($\Delta$IQ 0.01, Table~\ref{tab:main_comparison}).
On a 20-minute, 817\,m campus walk, 22 revisits 3.8--11.9 minutes apart reach 22.5\,dB PSNR against first visits, versus 14.3\,dB for SANA-WM.

\begin{figure*}[t]
\centering
\includegraphics[width=1\textwidth]{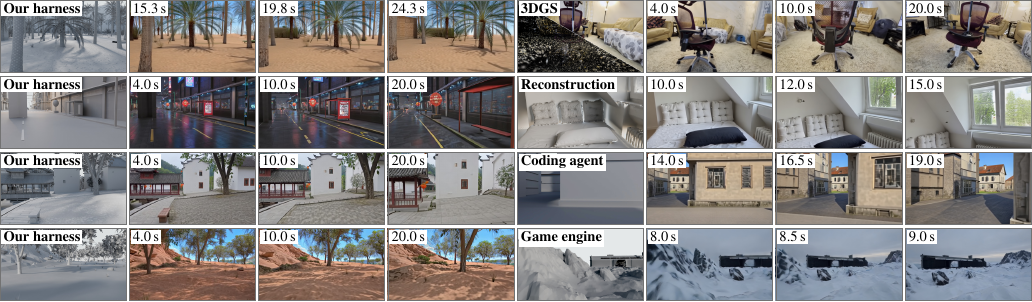}
\par\vspace{-3pt}
\caption{\textbf{\model\ renders worlds from varied geometry sources.} Left: Scene Harness. Right: an orbit of a held-out DL3DV-10K living room~\cite{dl3dv} (3DGS depth and reference renders~\cite{kerbl3dgs}), a ScanNet++ scan~\cite{scannetpp}, an agent-built town and an unseen TartanAir scene~\cite{tartanair}.}
\label{fig:sources}
\vspace{-6pt}
\end{figure*}

\subsection{Scene Harness}
\label{sec:exp_3d}
\noindent\textbf{Protocol.}
Scene Harness (Sec.~\ref{sec:scene-language}) is an optional approach for building large world scaffolds from text prompts with lightweight LLMs. We evaluate whether it achieves competitive scene quality while reducing construction time and compute.
We test Scene Harness with four LLMs against four coding-agent configurations, allowing each coding agent 1\,h per prompt. The benchmark comprises 16 diverse prompts, one per scene category, each requiring a 500\,m GLB scene without external assets or learned geometry generators. We also evaluated eight additional prompts.
Two blinded judges from different model families (Opus~5.5 and GPT-6.1-Sol) score six criteria on a 1--10 scale. We compare configurations using mean judge scores and report a pairwise advantage only when both judges favor the same configuration.

\noindent\textbf{Results.}
Across four LLMs, Scene Harness achieves overall scores of 5.55--5.84 and builds 500\,m scenes in 3.25--4.36\,min (Table~\ref{tab:3d_compact}).
With Haiku~4.5, its overall score reaches 5.78, compared with 2.31 for Claude Code using the same model. Construction takes 4.03\,min in model compute per scene, reducing time by about 60\% and compute by 97\% relative to that configuration.
The Haiku configuration also scores higher in overall quality than Codex with either GPT-5.6-Sol or GPT-5.6-Luna; its fidelity difference from Codex with GPT-5.6-Sol is not significant. Only Claude Code with Opus~5.5 scores higher in both overall quality and fidelity, taking 41.61\,min.

\begin{table}[t]
\centering
\caption{\textbf{Scene construction on 16 prompts.} Overall and Fidelity: two-judge means (1--10) $\pm$ s.d.\ over prompts; minutes; $^\ast$maximum reasoning effort.}
\label{tab:3d_compact}
\vspace{-3pt}
\scriptsize
\setlength{\tabcolsep}{2.4pt}
\begin{tabular}{@{}l r r r r@{}}
\toprule
Method & Overall & Fidelity & Min \\
\midrule
Claude Code + Opus~5.5$^\ast$ & 6.34{\tiny$\pm$0.55} & 8.56{\tiny$\pm$0.21} & 41.61 \\
Codex + GPT-5.6-Sol$^\ast$ & 5.03{\tiny$\pm$0.27} & 7.70{\tiny$\pm$0.61} & 45.52 \\
Claude Code + Haiku~4.5 & 2.31{\tiny$\pm$0.63} & 3.64{\tiny$\pm$1.14} & 10.19 \\
Codex + GPT-5.6-Luna & 2.70{\tiny$\pm$0.65} & 4.62{\tiny$\pm$1.63} & 26.81 \\
\midrule
\oursrow Ours + Haiku~4.5 & 5.78{\tiny$\pm$0.79} & 7.21{\tiny$\pm$1.60} & 4.03 \\
\oursrow Ours + GPT-5.6-Luna & 5.70{\tiny$\pm$0.86} & 7.28{\tiny$\pm$1.54} & 4.36 \\
\bottomrule
\end{tabular}
\vspace{-6pt}
\end{table}

\subsection{Worlds from Diverse Sources}
\label{sec:exp_revisit}

\noindent\textbf{Worlds from Varied Sources.}
\model\ renders navigable worlds from diverse geometry sources, including Scene Harness, coding agents, game-engine environments, and real-world reconstructions (Fig.~\ref{fig:sources}). Rendered depth provides a shared geometric control interface across these sources, accommodating incomplete scanned meshes and 3DGS (expected termination depth). Scene Harness enables rapid construction of large scenes at low compute, while coding agents and existing 3D assets provide additional scene content. Across these sources, \model\ generates realistic appearance as the camera explores the supplied geometry.

\begin{figure}[tbp]
\centering
\includegraphics[width=\columnwidth]{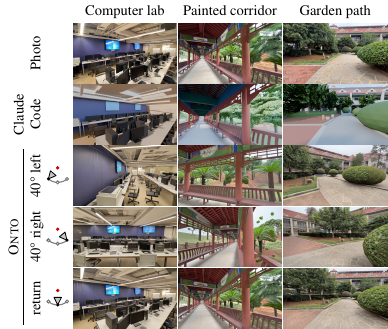}
\par\vspace{-1mm}%
\caption{\textbf{Image to world.} From one photo, \model\ orbits about $40^\circ$ to either side and returns to the photo's pose; a coding agent builds the observed and unseen geometry.}
\label{fig:img2world}
\vspace{-3mm}
\end{figure}

\noindent\textbf{Image to World.}
Given a single real photograph, we use a coding agent (Claude Code with Opus~5.5) to construct a 3D scaffold of the visible scene and plausible unseen surroundings. We initialize spatial memory with the photo, allowing \model\ to render novel side views and revisit the original camera pose with consistent appearance (Fig.~\ref{fig:img2world}).

\begin{figure*}[t]
\centering
\includegraphics[width=1\textwidth]{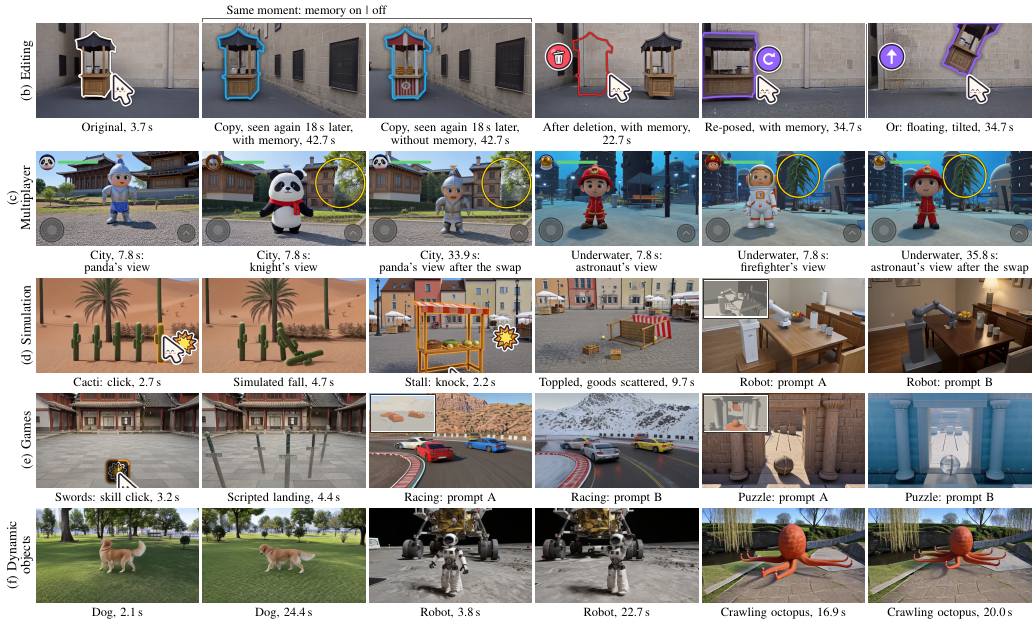}
\par\vspace{-3mm}
\caption{\textbf{Applications of \model's persistent world.} (a)~Roaming is shown in Figs.~\ref{fig:teaser} and~\ref{fig:sources}. (b)~Copy, delete, and move objects. (c)~Players share one memory; circles mark objects both players see. (d)~Simulations and (e)~games supply geometry and motion; prompts A and B restyle one mesh (inset). (f)~Articulated parts carry local memory. Overlays are added after generation.}
\label{fig:apps}
\vspace{-6pt}%
\end{figure*}

\subsection{Applications}
\label{sec:exp_apps}
\noindent\textbf{Editing and multiplayer.}
The explicit scaffold and spatial memory provide a shared, persistent world state. Geometry and memory can be edited together to insert, copy, delete, or move objects without retraining; copies retain their source's appearance after a prompt change (Fig.~\ref{fig:apps}b).
Players share the scaffold and read and write the same memory in world coordinates, while rendering their views independently (Fig.~\ref{fig:apps}c). This supports continued exploration and cross-player revisits beyond the recent video context, without the multiplayer self-attention used by Solaris~\cite{solaris}.
When B replays A's poses 32\,s later with independent noise, median cross-player PSNR reaches 24.9\,dB with shared memory, compared with 16.9\,dB without memory and 17.7\,dB with B's own memory.

\begin{figure}[tbp]
\centering
\includegraphics[width=\columnwidth]{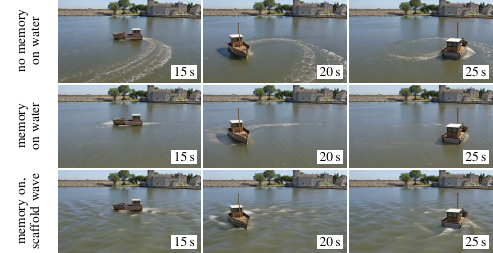}
\par\vspace{-3mm}
\caption{\textbf{Limitation.} Memory on water calms the wave down while scaffold motion keeps water moving.}
\label{fig:limit_water}
\vspace{-6mm}
\end{figure}

\noindent\textbf{Simulation, games, and dynamic scenes.}
Simulators, scripts, or games written by coding agents update the scaffold, and \model\ renders the resulting states. Examples include MuJoCo~\cite{mujoco} impacts, embodied interaction through household robot tasks, and racing, puzzle, and shooting games restyled by text prompts (Fig.~\ref{fig:apps}d,e).
Object-local memories follow moving bodies and articulated parts, including characters rigged from single images, preserving their appearance when they leave and re-enter view (Fig.~\ref{fig:apps}f).
The supplementary video further demonstrates nonrigid effects, including flames and fountains from scaffolds with particle dynamics.
\Needspace{8\baselineskip}

\section{Conclusion}
\label{sec:conclusion}
\method\ renders creates a persistent 3D world and then renders views with spatial memory, whether supplied by coding agents, reconstructed from real scenes, produced by a game engine, or built with Scene Harness.
Its causal few-step renderer keeps feature memory on the scaffold's voxels, follows camera controls, and restores scene appearance on exact revisits.
With the same frame~0 and scaffold depth, \method\ outperforms the tested memory methods on simple revisits.
This persistent, controllable world state supports embodied AI training and evaluation across diverse visual styles, as well as rapid prototyping of interactive games.

\noindent\textbf{Limitations and future work.}
Feature memory preserves appearance but can suppress dynamic textures such as waves.
This can be mitigated by generating these textures afresh without storing memories on them, or by driving their motion through the dynamic geometric textures, as with waves and the boat's wake (Fig.~\ref{fig:limit_water}).
More training data with evolving textures could help \model\ learn which features to preserve and which to regenerate, reducing reliance on dynamic geometric textures and manual memory-writing rules.

\FloatBarrier
\section*{LLM Usage Statement}
Large language models (LLMs) were used in three ways.
First, as part of the method and its evaluation: coding agents (Claude Code and Codex CLI) build scene scaffolds from text or photo prompts, lightweight LLMs settle the choices our scene harness's rules leave open and set its semantic settings, and LLM judges score the constructed scenes (Sec.~\ref{sec:exp_3d}).
Second, as research assistants: LLM-based coding agents helped write and debug code, run and monitor experiments, process results, and search the literature.
Third, as writing assistants: LLMs helped draft, edit, and critique the text and captions.
The authors take full responsibility for the content of this paper, including its claims, numbers, and references.\par%
{\small
\setlength{\bibsep}{1pt}

}
\end{document}